\documentclass[conference]{IEEEtran}
\usepackage{times}

\usepackage[numbers]{natbib}
\usepackage{multicol}
\usepackage{amsmath}
\usepackage{amssymb}
\usepackage{graphicx}
\usepackage{booktabs}
\usepackage{xurl}
\usepackage{float}
\usepackage{tabularx}
\usepackage{multirow}
\usepackage[table]{xcolor}
\usepackage{pifont}

\definecolor{methodteal}{HTML}{286C70}
\definecolor{oursbg}{HTML}{E7F2F0}

\newcommand{\yespt}{\ding{51}}
\newcommand{\nopt}{\ding{55}}
\newcommand{\best}[1]{\textbf{#1}}
\newcommand{\second}[1]{\underline{#1}}
\newcommand{\methodref}[1]{\textcolor{methodteal}{(#1)}}
\usepackage[bookmarks=true]{hyperref}
\hypersetup{pdftitle={DuoWAM: Dual-Level Predictive Representation Learning for Robot Manipulation}, pdfauthor={Zihang Wang, Xuanhan Wang, Huaxin Pei, Kun Ren, Hao Huang, Mengkai Shi, Jianming Hu, Shuo Feng}}
\begin{document}

\title{DuoWAM: Dual-Level Predictive Representation Learning for Robot Manipulation}

\author{%
    \IEEEauthorblockN{%
        Zihang Wang$^{1,2,*}$, Xuanhan Wang$^{1,2,*}$,
        Huaxin Pei$^{2}$, Kun Ren$^{2}$,\\
        Hao Huang$^{1}$,
        Mengkai Shi$^{2}$, Jianming Hu$^{1,\dagger}$,
        and Shuo Feng$^{1,2,\dagger}$
    }
    \IEEEauthorblockA{%
        $^{1}$Tsinghua University\qquad $^{2}$Dense-AI\\
        $^{*}$Equal contribution.\qquad
        $^{\dagger}$Corresponding authors.
    }
}

\maketitle

\begin{abstract}
Future prediction provides a way to learn scene changes for robot manipulation, yet how to use future information in demonstrations to learn representations that better support control remains an open question. We propose DuoWAM, which learns predictive representations at two levels: encoding changes within samples and organizing relations across samples. Within samples, we learn dense latent dynamics indexed by camera view, spatial location, and future time from current and future observations, allowing future observations to provide both prediction targets and structured conditions describing scene changes. Across samples, we construct behavioral relations from current robot states and future action sequences and use them to supervise representation similarities within a batch, thereby organizing the representation space. DuoWAM achieves an overall success rate of 85.2\% across seven perturbation categories on LIBERO-Plus, improving upon the base predictive policy by 5.3 percentage points under the same policy-training configuration. It also achieves an average success rate of 52.5\% across 24 kitchen manipulation tasks on RoboCasa.
\end{abstract}

\section{Introduction}
Robot manipulation requires visual representations that support action selection. Recent advances in large-scale video pretraining have provided rich perceptual priors, advancing transferable visual representations and predictive robot policies~\cite{vjepa21,vjepa_policy}. To make visual representations more useful for control, prior work has explored task-progress learning and future prediction~\cite{vip,vjepa_policy}. As future prediction becomes increasingly integrated into policy learning, a central question emerges: \emph{How should predictive representations encode scene changes and organize relations across samples to better support robot control?}

\begin{figure*}[t]
    \centering
    \includegraphics[width=\textwidth]{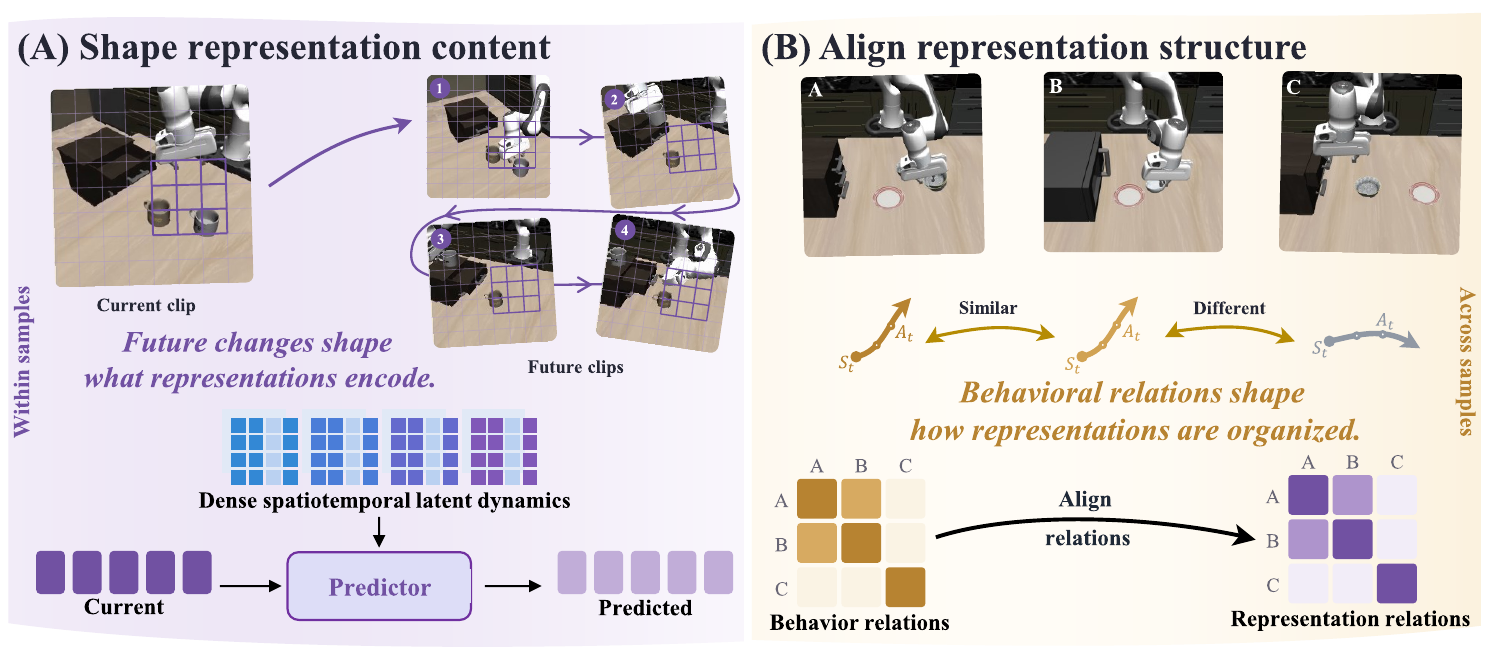}
    \caption{%
        \textbf{Two complementary aspects of DuoWAM's design.}
        (A) Within samples, dense spatiotemporal latent dynamics
        provide structured conditions for future-feature prediction,
        shaping what predictive representations encode.
        (B) Across samples, behavioral relations derived from
            current robot states and future demonstrated actions
            shape how these representations are organized.
    }
    \label{fig:front}
\end{figure*}

First, robot manipulation involves local scene changes that unfold over time, such as gripper approach and finger closure. Prior work uses explicit motion information to enrich policy representations, but this typically requires additional signal-extraction pipelines~\cite{ec_flow}. Latent transition modeling offers an alternative. For example, LaWAM uses latent actions learned from visual transitions to condition future-feature prediction~\cite{lawam}. We further explore the following question: \emph{Can we learn dense latent dynamics indexed by spatial location and future time directly from visual features to shape predictive representations without additional explicit geometric or motion supervision?}

Second, encoding spatiotemporal changes does not ensure that the predictive representation space reflects behavioral relations. Similar observations may precede different actions, whereas observations from different viewpoints may correspond to similar behaviors. Future-feature prediction supervises individual prediction targets but does not explicitly constrain representation relations across samples. Prior work defines control-relevant similarities through task progress or robot proprioceptive states~\cite{vip,rscl}. We further use behavioral relations jointly characterized by current states and future action sequences to organize the predictive representation space, accounting for both the starting conditions and subsequent evolution of behavior.

We introduce \textbf{DuoWAM: Dual-Level Predictive Representation Learning for Robot Manipulation}. Our approach rests on two insights: (1) for control, dense spatiotemporal latent dynamics can shape the changes encoded by representations, while cross-sample behavioral relations can constrain the organization of the representation space; and (2) future observations and action sequences in demonstrations provide not only predictive supervision but also structural information for shaping predictive representations. Based on this design, we propose two testable hypotheses:

\textbf{H1 (Shaping representations).}
With matched demonstration data and training budgets, conditioning on dense latent dynamics improves out-of-distribution policy generalization compared with future-feature prediction alone.

\textbf{H2 (Aligning representations).}
Behavioral relational alignment based jointly on current states and future action sequences improves out-of-distribution policy generalization and provides additional gains on top of dense dynamics learning.

Our main contributions are:
\begin{itemize}
    \item We propose a method for \textbf{shaping representation content} through conditioning on dense spatiotemporal latent dynamics, without additional explicit geometric or motion supervision.

    \item We \textbf{align representation structure} by using behavioral relations jointly defined by current states and future actions to supervise cross-sample representation similarities.

    \item We evaluate DuoWAM on LIBERO-Plus and RoboCasa-GR1, with controlled ablations on LIBERO-Plus to test both hypotheses.
\end{itemize}

\section{Related Work}
\textbf{Predictive representations for control.}
V-JEPA Policy jointly learns a future-feature predictor and an action expert on top of a frozen predictive visual encoder~\cite{vjepa_policy}. Building on this framework, DuoWAM investigates how dense latent dynamics and behavioral relational supervision can shape predictive representations for control.

\textbf{Explicit and latent transition modeling.}
EC-Flow models explicit motion through embodiment-centric flow prediction~\cite{ec_flow}. LaWAM learns latent actions that modulate a world model to predict future visual features~\cite{lawam}. DuoWAM instead injects dense latent dynamics indexed by camera view, spatial location, and future time into prediction queries. These latent codes are learned directly from visual features without additional explicit geometric or motion supervision.

\textbf{Representation organization for control.}
VIP learns visual representations through goal-conditioned value learning~\cite{vip}, while RS-CL uses relative distances between proprioceptive states to provide soft contrastive supervision for VLA representations~\cite{rscl}. DuoWAM jointly uses current robot states and future demonstrated action sequences to define behavioral relations that supervise pairwise similarities between predictor representations within a batch. This supervision incorporates both starting conditions and subsequent behavior.

\begin{figure*}[!t]
    \centering
    \includegraphics[width=\textwidth]{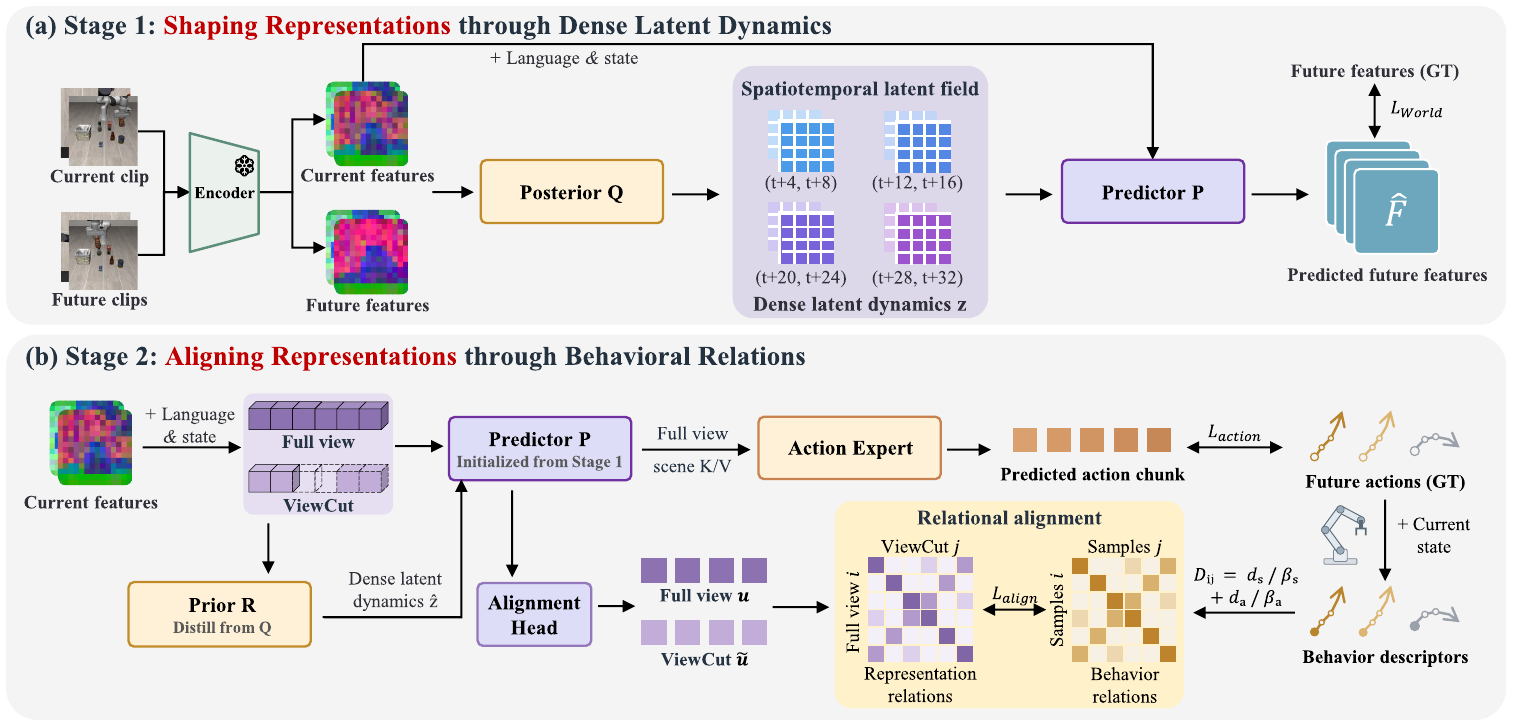}
    \caption{%
        \textbf{Overview of DuoWAM.}
        (a) Stage 1 jointly trains posterior $Q$ and world
        predictor $P$ through dense latent transition conditioning.
        (b) Stage 2 transfers $P$, distills the frozen $Q$ into
        prior network $R$, and trains the action expert.
        Behavioral relations from current states and future
        actions supervise batch-wise representation similarities.
        Future observations and actions are used only for training.
    }
    \label{fig:overview}
\end{figure*}

\section{Method}
\subsection{Problem Formulation and Overview}
We study language-conditioned robot manipulation. Given a current observation clip $o_t$, a language instruction $\ell$, and a proprioceptive state $s_t$, a policy generates an action sequence $A_t=(a_t,\ldots,a_{t+H-1})$ of horizon $H$. Training samples are temporal windows from demonstrations containing these inputs, future observation clips $o_t^{+}$, and demonstrated actions; the latter two provide supervision only during training.

As illustrated in Fig.~\ref{fig:overview}, DuoWAM builds on V-JEPA Policy~\cite{vjepa_policy}, adopting its frozen V-JEPA 2.1 encoder~\cite{vjepa21}, predictor, and flow-matching action expert architectures. In Stage 1, the posterior network $Q$ learns dense latent dynamics from current and future visual features to condition future-feature prediction by $P$. In Stage 2, we initialize $P$ from Stage 1 and continue optimizing it, train the prior network $R$ with the frozen $Q$ as a teacher to generate latent conditions from current inputs, and jointly train the action expert. Meanwhile, behavioral relations defined by current states and future actions supervise pairwise similarities among the alignment head's output representations within a batch.

\subsection{Shaping Representation Content through Dense Latent Dynamics}
\textbf{Encoding dense latent dynamics.}
To capture spatiotemporal changes during manipulation, we jointly model current and future observation clips, learning a latent transition code for each spatial patch in each view and future block to form a dense, spatiotemporally indexed latent field. A frozen visual encoder extracts features $F_t,F_t^{+}$ from the current clip and $K$ future clips. The posterior network $Q_\phi$ projects these features, adds learned view, spatial, and temporal-block embeddings, and jointly processes them with a Transformer to predict a Gaussian posterior at each future patch:
\begin{equation}
    q_\phi(z\mid F_t,F_t^{+})
    =\mathcal{N}\!\left(
        \mu_\phi,\operatorname{diag}(\sigma_\phi^2)
    \right).
    \label{eq:dense_posterior}
\end{equation}
Here, $\phi$ denotes network parameters, $\mu_\phi,\sigma_\phi$ are the posterior mean and standard deviation, and $\operatorname{diag}$ constructs a diagonal covariance matrix. The latent field $z\in\mathbb{R}^{V\times K\times N\times d_z}$ is indexed by view, future block, and spatial patch; $V,N,d_z$ denote the number of views, patches per view per block, and latent dimensions, respectively. Stage 1 uses reparameterized samples $z=\mu_\phi+\sigma_\phi\odot\epsilon$, where $\epsilon\sim\mathcal{N}(0,I)$ is standard Gaussian noise and $\odot$ denotes element-wise multiplication.

\textbf{Shaping representation content through latent dynamics conditioning.}
Latent codes are linearly projected and added to the corresponding future queries:
\begin{equation}
\begin{aligned}
    \widetilde q_{v,k,p}
    &=q_{v,k,p}+W_z z_{v,k,p}+b_z,\\
    \widehat F_t^{+}
    &=P_\theta(F_t,\widetilde q,\ell,s_t).
\end{aligned}
\label{eq:transition_conditioning}
\end{equation}
Here, $v,k,p$ index views, future blocks, and patches; $q,\widetilde q$ denote original and conditioned queries; $W_z,b_z$ are projection parameters; $P_\theta$ is the predictor with parameters $\theta$; and $\widehat F_t^{+}$ denotes predicted future features. The instruction $\ell$ and state $s_t$ are defined above. Stage 1 jointly trains $Q_\phi$, the latent projection, and $P_\theta$:
\begin{equation}
    \mathcal{L}_{\mathrm{stage1}}
    =\mathcal{L}_{\mathrm{world}}
    +\frac{\beta_{\mathrm{KL}}}{VKNd_z}
    D_{\mathrm{KL}}\!\left(
        q_\phi\,\|\,\mathcal{N}(0,I)
    \right),
    \label{eq:stage1_objective}
\end{equation}
where $\mathcal{L}_{\mathrm{world}}$ is the mean absolute prediction error in future features, $D_{\mathrm{KL}}$ denotes KL divergence, and $\beta_{\mathrm{KL}}$ is the regularization weight. Future observations thus provide both prediction targets and latent dynamics conditions.

\textbf{Distilling the posterior into the prior.}
Stage 2 initializes $P_\theta$ and the latent projection from Stage 1 and continues optimizing them. We freeze $Q_\phi$ and train the prior network $R_\psi$ to regress the posterior mean from current inputs:
\begin{equation}
\begin{aligned}
    \widehat z&=R_\psi(F_t,\ell,s_t),\\
    \mathcal{L}_{\mathrm{latent}}
    &=\frac{
        \|\widehat z-\operatorname{sg}(\mu_\phi)\|_F^2
    }{VKNd_z}.
\end{aligned}
\label{eq:latent_distillation}
\end{equation}
Here, $\psi$ denotes prior network parameters, $\widehat z$ is the predicted latent field, $\mu_\phi$ is computed from current and future features, $\operatorname{sg}$ denotes stop-gradient, and $\|\cdot\|_F$ is the Frobenius norm. Both policy training and inference use $\widehat z$ as the transition conditions, requiring no future observations at inference.

\begin{table*}[!t]
\centering
\caption{%
    \textbf{Task success rates (\%) on LIBERO-Plus.} \textbf{Bold}/\underline{underlined}: best/second-best per column.
    Params.: billions (source-specific); Action P.T.: action pretraining.
    Cam./Init./Lang.: camera viewpoint/robot initial state/language perturbations.
    Some baseline results follow prior work~\cite{vjepa_policy,imagewam,prts}. V-JEPA Policy: our reproduction.
}
\label{tab:main_libero_plus}

\arrayrulecolor{black}

\begin{tabularx}{\textwidth}{@{}lcc|*{8}{>{\centering\arraybackslash}X}@{}}

& & & \multicolumn{8}{c}{\textbf{LIBERO-Plus}} \\

\textbf{Method}
& \begin{tabular}[c]{@{}c@{}}
    \textbf{Params.}\\\textbf{(B)}
  \end{tabular}
& \begin{tabular}[c]{@{}c@{}}
    \textbf{Action}\\\textbf{P.T.}
  \end{tabular}
& \textbf{Avg.}
& \textbf{Cam.}
& \textbf{Init.}
& \textbf{Lang.}
& \textbf{Light}
& \textbf{Texture}
& \textbf{Noise}
& \textbf{Layout} \\

\midrule

OpenVLA-OFT \methodref{\citeauthor{openvla_oft}, \citeyear{openvla_oft}}
& 7.7 & \yespt
& 69.6 & 56.4 & 31.9 & 79.5
& 88.7 & 93.3 & 75.8 & 74.2 \\

$\pi_0$ \methodref{\citeauthor{pi0}, \citeyear{pi0}}
& 3.3 & \yespt
& 53.6 & 13.8 & 6.0 & 58.8
& 85.0 & 81.4 & 79.0 & 68.9 \\

VLA-JEPA \methodref{\citeauthor{vla_jepa}, \citeyear{vla_jepa}}
& 2.3 & \yespt
& 79.5 & 63.3 & 67.1 & 85.4
& 95.6 & 93.6 & 66.3 & \best{85.1} \\

PRTS \methodref{\citeauthor{prts}, \citeyear{prts}}
& 5.0 & \yespt
& 81.4 & 59.5 & 72.4 & \second{89.6}
& 96.5 & \best{96.7} & 81.3 & 83.3 \\

\midrule

ResVLA \methodref{\citeauthor{resvla}, \citeyear{resvla}}
& 4.0 & \nopt
& 76.9 & 53.2 & 57.5 & 88.2
& 94.5 & \second{96.3} & 81.8 & 78.3 \\

StarVLA-$\pi$ \methodref{\citeauthor{starvla}, \citeyear{starvla}}
& 7.8 & \nopt
& 77.0 & 64.3 & 57.2 & 82.8
& 94.2 & 94.0 & 79.6 & 78.2 \\

Fast-WAM \methodref{\citeauthor{fastwam}, \citeyear{fastwam}}
& 6.0 & \nopt
& 51.5 & 16.4 & 44.5 & 68.9
& 78.2 & 53.7 & 37.7 & 60.7 \\

ImageWAM \methodref{\citeauthor{imagewam}, \citeyear{imagewam}}
& 4.5 & \nopt
& \second{83.1} & \best{80.8} & 50.3 & \best{91.4}
& \second{98.1} & 85.5 & \second{93.8} & 80.5 \\

JEPA-WAM \methodref{\citeauthor{jepa_wam}, \citeyear{jepa_wam}}
& 1.3 & \nopt
& 79.2 & \second{79.2} & 59.2 & 68.2
& 93.3 & 94.6 & 83.6 & 76.1 \\

V-JEPA Policy \methodref{\citeauthor{vjepa_policy}, \citeyear{vjepa_policy}}
& 0.9 & \nopt
& 79.9 & 63.9 & \second{85.7} & 66.4
& 95.5 & 83.6 & 88.4 & 81.0 \\

\midrule

\rowcolor{oursbg}
\textbf{DuoWAM (Ours)}
& 1.0 & \nopt
& \best{85.2} & 64.5 & \best{93.4} & 70.8
& \best{98.6} & 93.3 & \best{97.3} & \second{84.7} \\

\bottomrule
\end{tabularx}
\end{table*}

\subsection{Aligning Representation Structure through Behavioral Relations}
\textbf{Defining behavioral relations.}
We construct structural supervision from current robot states and future action sequences. For a batch of $B$ samples, behavioral distances and soft targets are defined as
\begin{equation}
\begin{aligned}
    D_{ij}
    &=\frac{d_s(s_i,s_j)}{\beta_s}
      +\frac{d_a(A_i,A_j)}{\beta_a},\\
    w_{ij}
    &=\frac{m_{ij}\exp(-D_{ij})}
      {\sum_{k=1}^{B}m_{ik}\exp(-D_{ik})}.
\end{aligned}
\label{eq:behavioral_targets}
\end{equation}
Here, $i,j$ index samples, and $s_i,A_i$ denote the current state and future demonstrated action sequence. The state distance $d_s$ combines scale-normalized differences in end-effector position, orientation, and gripper state. The action distance $d_a$ computes mean squared errors over time and dimensions for the translation, rotation, and gripper components of normalized action sequences, then averages the three component-wise errors. The positive parameters $\beta_s,\beta_a$ control distance scales. The instruction mask $m_{ij}$ equals one when the instructions match and zero otherwise. The soft targets $w_{ij}$ capture similarity in both the starting conditions and subsequent evolution of behavior.

\textbf{Constructing representation relations.}
Following the feature-level view augmentation in RS-CL~\cite{rscl}, we randomly remove the features of one camera view to construct a ViewCut input. The full-view and ViewCut branches share the prior network $R_\psi$, predictor $P_\theta$, and alignment head. The alignment head reads current-observation tokens after the pre-self-attention normalization in the final Transformer block of $P_\theta$, then applies attention pooling, an MLP, and $L_2$ normalization to obtain embeddings $u_i$ and $\widetilde u_i$ for the two branches. Each full-view embedding is compared with all ViewCut embeddings in the batch:
\begin{equation}
    p_{ij}
    =\frac{\exp(u_i^\top\widetilde u_j/\tau)}
    {\sum_{k=1}^{B}\exp(u_i^\top\widetilde u_k/\tau)}.
    \label{eq:representation_relations}
\end{equation}
Here, $\tau>0$ is a temperature parameter, and the inner product of normalized embeddings equals cosine similarity.

\textbf{Aligning relational structure.}
We supervise the predicted relation distribution with the behavioral soft targets:
\begin{equation}
    \mathcal{L}_{\mathrm{align}}
    =-\frac{1}{B}
    \sum_{i=1}^{B}\sum_{j=1}^{B}
    \operatorname{sg}(w_{ij})\log p_{ij}.
    \label{eq:alignment_loss}
\end{equation}
Here, $\operatorname{sg}$ denotes stop-gradient. This objective encourages cross-view consistency while allowing distinct samples with similar behaviors to receive higher matching weights, thereby organizing the representation space through behavioral relations. The alignment head and behavioral targets are used only during training.

\textbf{Stage 2 objective.}
We jointly optimize
\begin{equation}
\begin{aligned}
\mathcal{L}_{\mathrm{stage2}}
={}&\mathcal{L}_{\mathrm{world}}
+\mathcal{L}_{\mathrm{action}}
+0.1\mathcal{L}_{\mathrm{latent}}\\
&+\lambda_{\mathrm{align}}\mathcal{L}_{\mathrm{align}},
\end{aligned}
\label{eq:stage2_objective}
\end{equation}
where $\mathcal{L}_{\mathrm{action}}$ is the flow-matching MSE and
$\lambda_{\mathrm{align}}=0.05[1+\cos(\pi u/U)]$
at optimization step $u$ of $U$ total Stage 2 steps.

\section{Experiments}
\subsection{Experimental Setup}
We evaluate DuoWAM on LIBERO-Plus~\cite{libero_plus} and the RoboCasa-GR1 tabletop task suite~\cite{robocasa,vjepa_policy}. For LIBERO-Plus, we train on 2,000 demonstrations from standard LIBERO~\cite{libero} and conduct zero-shot evaluation under seven perturbation categories, totaling 10,030 episodes. For RoboCasa-GR1, we use 24 tasks with 1,000 training demonstrations and 50 evaluation episodes per task, totaling 1,200 evaluation episodes.

DuoWAM uses two-stage training. On LIBERO, Stages~1 and~2 run for 20,820 and 21,360 optimization steps, respectively, with a global batch size of 128. On RoboCasa-GR1, each stage runs for 50,000 steps with a global batch size of 256. We use AdamW with a peak learning rate of $10^{-4}$ and weight decay of $0.01$. The visual encoder remains frozen throughout training. Stage~2 initializes the predictor $P$ from Stage~1 and continues optimizing it. LIBERO uses two views and four future blocks, whereas RoboCasa-GR1 uses one view and two future blocks. ViewCut removes one view in LIBERO and randomly retains one spatial half in RoboCasa-GR1.

We use task success rate as the evaluation metric. The overall LIBERO-Plus success rate is averaged across perturbation categories, weighted by their evaluation episode counts; for RoboCasa-GR1, we report the mean success rate across the 24 tasks. Methods evaluated by us use consistent task instances and evaluation configurations. Literature results are reported as published, and DuoWAM's reported parameter count is an inference-time estimate.

\begin{table}[!ht]
\centering
\caption{%
    \textbf{Success rates (\%) on RoboCasa-GR1 tabletop tasks.}
    \textbf{Bold}/\underline{underlined}: best/second-best.
    Action P.T.: action pretraining.
    Some baseline results follow prior
    work~\cite{vjepa_policy,starvla}.
}
\label{tab:main_robocasa}
\arrayrulecolor{black}
\begin{tabularx}{\columnwidth}{@{}Xccc@{}}
\toprule
\textbf{Method}
& \begin{tabular}[c]{@{}c@{}}\textbf{Params.}\\\textbf{(B)}\end{tabular}
& \begin{tabular}[c]{@{}c@{}}\textbf{Action}\\\textbf{P.T.}\end{tabular}
& \begin{tabular}[c]{@{}c@{}}\textbf{Success}\\\textbf{(\%)}\end{tabular} \\
\midrule
ABot-M0 \methodref{\citeauthor{abot_m0}, \citeyear{abot_m0}}
& 4.6 & \yespt & \best{58.3} \\
GR00T N1.6 \methodref{\citeauthor{groot_n16}, \citeyear{groot_n16}}
& 3.0 & \yespt & 47.6 \\
$\pi_{0.5}$ \methodref{\citeauthor{pi05}, \citeyear{pi05}}
& 3.3 & \yespt & 37.0 \\
\midrule
StarVLA-$\pi$ \methodref{\citeauthor{starvla}, \citeyear{starvla}}
& 7.8 & \nopt & 43.9 \\
V-JEPA Policy \methodref{\citeauthor{vjepa_policy}, \citeyear{vjepa_policy}}
& 0.9 & \nopt & 50.9 \\
\midrule
\rowcolor{oursbg}
\textbf{DuoWAM (Ours)} & 1.0 & \nopt & \second{52.5} \\
\bottomrule
\end{tabularx}
\end{table}

\subsection{Manipulation Performance and Generalization}
\noindent\textbf{Generalization on LIBERO-Plus.}
As shown in Table~\ref{tab:main_libero_plus}, DuoWAM achieves an overall success rate of 85.2\%, exceeding the V-JEPA Policy baseline trained with the same policy-training configuration (79.9\%) by 5.3 percentage points. Improvements span all seven perturbation categories. Specifically, success rates under background texture, sensor noise, and robot initial state perturbations reach 93.3\%, 97.3\%, and 93.4\%, respectively, improving upon the baseline by 9.7, 8.9, and 7.7 percentage points. DuoWAM also exceeds the literature-reported results of PRTS (81.4\%) and ImageWAM (83.1\%), achieving competitive generalization with an estimated 1.0B inference-time parameters and without additional action-supervised policy pretraining.

\noindent\textbf{Manipulation performance on RoboCasa-GR1.}
As shown in Table~\ref{tab:main_robocasa}, DuoWAM achieves a mean success rate of 52.5\% across 24 tabletop manipulation tasks, exceeding the literature-reported 50.9\% of V-JEPA Policy and remaining competitive with larger manipulation policies. This comparison provides further evidence of the framework's applicability across manipulation benchmarks.

These results demonstrate the performance of the complete framework on both benchmarks. We next use controlled ablations on LIBERO-Plus to examine the respective contributions of dense latent dynamics and behavioral relational alignment.

\begin{table}[!ht]
\centering
\caption{%
    \textbf{Ablation on LIBERO-Plus (success rate, \%).}
    \textbf{Bold}/\underline{underlined}: best/second-best.
}
\label{tab:ablation_h1_h2}

\begin{tabularx}{\columnwidth}{@{}Xcccc@{}}

\textbf{Configuration} & Stage 1 & Dense & Align. & \textbf{Avg.} $\uparrow$ \\

\midrule

V-JEPA Policy
& \nopt & \nopt & \nopt & 79.9 \\

+ Future-prediction pretraining
& \yespt & \nopt & \nopt & 79.6 \\

+ Dense latent dynamics
& \yespt & \yespt & \nopt & \second{83.7} \\

+ Behavioral alignment
& \nopt & \nopt & \yespt & 82.0 \\

\midrule

\rowcolor{oursbg}
\textbf{DuoWAM (Ours)}
& \yespt & \yespt & \yespt & \best{85.2} \\

\bottomrule
\end{tabularx}
\end{table}

\subsection{Testing H1: Dense Latent Dynamics}
We first test whether dense latent dynamics modeling improves policy generalization. Table~\ref{tab:ablation_h1_h2} compares V-JEPA Policy, a two-stage baseline with future-prediction pretraining alone, and a dense latent dynamics variant, all without behavioral relational alignment. All variants use the same 2,000 LIBERO demonstrations and 10,030 evaluation episodes; the two-stage variants have matched numbers of optimization steps in each corresponding stage. Stage~1, Dense, and Align.\ denote future-prediction pretraining, dense latent dynamics, and behavioral relational alignment, respectively. Each ``+'' configuration adds the indicated component to V-JEPA Policy.

Adding future-prediction pretraining alone yields a success rate of 79.6\%, compared with 79.9\% for the directly trained baseline. Introducing dense latent dynamics increases success to 83.7\%, a gain of 4.1 percentage points over the two-stage baseline with a matched training budget. Improvements span all seven perturbation categories, including gains of 8.2, 6.3, and 6.1 percentage points under background texture, sensor noise, and camera viewpoint perturbations, respectively. These results support H1 in the evaluated setting: learned dense latent dynamics further improve out-of-distribution policy generalization compared with future-feature prediction alone.

\begin{figure}[t]
    \centering
    \includegraphics[width=1\linewidth]{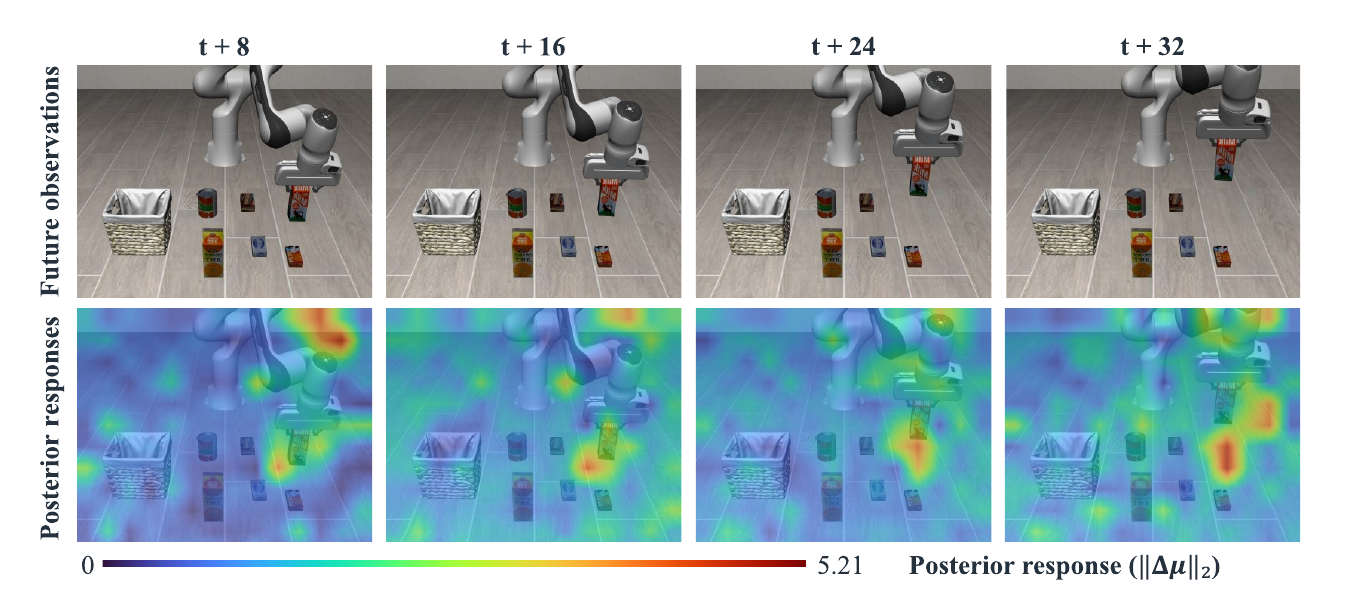}
    \caption{%
        \textbf{Latent responses to future-feature replacement.}
        Top: future-clip endpoint frames.
        Bottom: patch-wise posterior-mean changes
        $\|\Delta\mu\|_2$ on a shared color scale.
        Responses indicate sensitivity to future information,
        not physical displacement or prediction error.
    }
    \label{fig:h1_latent_response}
\end{figure}

Fig.~\ref{fig:h1_latent_response} provides a qualitative illustration using a training demonstration. We keep current inputs and token indices fixed, replace future features with normalized current features repeated at future positions, and visualize patch-wise changes in posterior means. These responses illustrate the sensitivity of latent codes to future information.

\subsection{Testing H2: Behavioral Relational Alignment}
We further test whether behavioral relational supervision can complement predictive policy learning. As shown in Table~\ref{tab:ablation_h1_h2}, adding behavioral relational alignment based jointly on current robot states and future action sequences to V-JEPA Policy increases the overall LIBERO-Plus success rate from 79.9\% to 82.0\%, a gain of 2.1 percentage points. Adding the same alignment objective to the dense latent dynamics model further increases success from 83.7\% to 85.2\%, a gain of 1.5 percentage points. Behavioral relational alignment improves overall performance in both base configurations, supporting H2: in the evaluated setting, this supervision improves out-of-distribution policy generalization and provides additional gains beyond dense latent dynamics learning.

\section{Conclusion}
We presented DuoWAM, which shapes predictive representations through within-sample changes and cross-sample relations by conditioning future-feature prediction on dense latent dynamics and constructing behavioral relational supervision from current states and future actions. DuoWAM achieves success rates of 85.2\% on LIBERO-Plus and 52.5\% on RoboCasa-GR1. Controlled ablations show that both mechanisms improve policy generalization in the evaluated setting, with behavioral relational alignment providing additional gains beyond dense latent dynamics.

\section{Future Work}
Future work will focus on real-world validation, large-scale pretraining, and broader generalization evaluation: assessing control performance, inference latency, and closed-loop deployment on physical robots; investigating how pretraining on large-scale video and robot demonstration datasets affects downstream transfer and demonstration efficiency; and extending evaluation to long-horizon tasks, diverse robot embodiments, and larger scene variations to examine the framework's applicability.


\bibliographystyle{plainnat}
\bibliography{references}

@article{abot_m0,
  author    = {Yang, Yandan and Zeng, Shuang and Lin, Tong and Chang, Xinyuan and Qi, Dekang and Xiao, Junjin
               and Liu, Haoyun and Chen, Ronghan and Chen, Yuzhi and Huo, Dongjie and Xiong, Feng
               and Wei, Xing and Ma, Zhiheng and Xu, Mu},
  title     = {\href{https://arxiv.org/abs/2602.11236}{{ABot-M0: VLA Foundation Model for Robotic Manipulation with Action Manifold Learning}}},
  journal   = {arXiv:2602.11236},
  year      = {2026}
}

@inproceedings{ec_flow,
  author    = {Chen, Yixiang and Li, Peiyan and Huang, Yan and Yang, Jiabing and Chen, Kehan and Wang, Liang},
  title     = {\href{https://openaccess.thecvf.com/content/ICCV2025/papers/Chen_EC-Flow_Enabling_Versatile_Robotic_Manipulation_from_Action-Unlabeled_Videos_via_Embodiment-Centric_ICCV_2025_paper.pdf}{{EC-Flow}: Enabling Versatile Robotic Manipulation from Action-Unlabeled Videos via Embodiment-Centric Flow}},
  booktitle = {ICCV},
  pages     = {11958--11968},
  year      = {2025}
}

@article{fastwam,
  author    = {Yuan, Tianyuan and Dong, Zibin and Liu, Yicheng and Zhao, Hang},
  title     = {\href{https://arxiv.org/abs/2603.16666}{{Fast-WAM: Do World Action Models Need Test-time Future Imagination?}}},
  journal   = {arXiv:2603.16666},
  year      = {2026}
}

@misc{groot_n16,
  author    = {{NVIDIA}},
  title     = {\href{https://research.nvidia.com/labs/gear/gr00t-n1_6/}{{GR00T N1.6}: An Improved Open Foundation Model for Generalist Humanoid Robots}},
  year      = {2025}
}

@article{imagewam,
  author    = {Zhang, Yuyang and Zhang, Wenyao and Qi, Zekun and Zhang, He and Lin, Haitao and Zhang, Jingbo
               and Mu, Yao and Yang, Xiaokang and Zeng, Wenjun and Jin, Xin},
  title     = {\href{https://arxiv.org/abs/2606.19531}{{ImageWAM: Do World Action Models Really Need Video Generation, or Just Image Editing?}}},
  journal   = {arXiv:2606.19531},
  year      = {2026}
}

@article{jepa_wam,
  author    = {Lin, Yihan and He, Jiawei and Bao, Shifeng and Zhao, Chen and Li, Yang and Wang, Xiaobo
               and Wang, Yan and Chi, Cheng and Zhang, Jing},
  title     = {\href{https://arxiv.org/abs/2608.09381}{{JEPA-WAM: Learning Vision-Language-Action Policies with Joint-Embedding World Modeling}}},
  journal   = {arXiv:2608.09381},
  year      = {2026}
}

@inproceedings{lawam,
  author    = {Chen, Jialei and Wang, Kai and Chen, Kang and Chen, Shuaihang and Gao, Feng and Tang, Wenhao
               and Li, Zhiyuan and Liu, Weilin and Yao, Zhuyu and Li, Boxun and Xu, Yuanbo and Yu, Chao},
  title     = {\href{https://arxiv.org/abs/2606.15768}{{LaWAM}: Latent World Action Models for Efficient Dynamics-Aware Robot Policies}},
  booktitle = {CoRL},
  year      = {2026}
}

@inproceedings{libero,
  author    = {Liu, Bo and Zhu, Yifeng and Gao, Chongkai and Feng, Yihao and Liu, Qiang and Zhu, Yuke
               and Stone, Peter},
  title     = {\href{https://papers.neurips.cc/paper_files/paper/2023/hash/8c3c666820ea055a77726d66fc7d447f-Abstract-Datasets_and_Benchmarks.html}{{LIBERO}: Benchmarking Knowledge Transfer for Lifelong Robot Learning}},
  booktitle = {NeurIPS},
  volume    = {36},
  year      = {2023}
}

@inproceedings{libero_plus,
  author    = {Fei, Senyu and Wang, Siyin and Shi, Junhao and Dai, Zihao and Cai, Jikun and Qian, Pengfang
               and Ji, Li and He, Xinzhe and Zhang, Shiduo and Fei, Zhaoye and Fu, Jinlan and Gong, Jingjing
               and Qiu, Xipeng},
  title     = {\href{https://openaccess.thecvf.com/content/CVPR2026/html/Fei_LIBERO-Plus_A_Progressive_Robustness_Benchmark_for_Visual-Language-Action_Models_CVPR_2026_paper.html}{{LIBERO-Plus}: A Progressive Robustness Benchmark for Visual-Language-Action Models}},
  booktitle = {CVPR},
  pages     = {38574--38583},
  year      = {2026}
}

@article{openvla_oft,
  author    = {Kim, Moo Jin and Finn, Chelsea and Liang, Percy},
  title     = {\href{https://arxiv.org/abs/2502.19645}{{Fine-Tuning Vision-Language-Action Models: Optimizing Speed and Success}}},
  journal   = {arXiv:2502.19645},
  year      = {2025}
}

@article{pi0,
  author    = {Black, Kevin and Brown, Noah and Driess, Danny and Esmail, Adnan and Equi, Michael
               and Finn, Chelsea and Fusai, Niccolo and Groom, Lachy and Hausman, Karol and Ichter, Brian
               and Jakubczak, Szymon and Jones, Tim and Ke, Liyiming and Levine, Sergey and Li-Bell, Adrian
               and Mothukuri, Mohith and Nair, Suraj and Pertsch, Karl and Shi, Lucy Xiaoyang
               and Tanner, James and Vuong, Quan and Walling, Anna and Wang, Haohuan and Zhilinsky, Ury},
  title     = {\href{https://arxiv.org/abs/2410.24164}{{$\pi_0$: A Vision-Language-Action Flow Model for General Robot Control}}},
  journal   = {arXiv:2410.24164},
  year      = {2024}
}

@inproceedings{pi05,
  author    = {Black, Kevin and Brown, Noah and Darpinian, James and Dhabalia, Karan and Driess, Danny
               and Esmail, Adnan and Equi, Michael Robert and Finn, Chelsea and Fusai, Niccolo
               and Galliker, Manuel Y. and Ghosh, Dibya and Groom, Lachy and Hausman, Karol and Ichter, Brian
               and Jakubczak, Szymon and Jones, Tim and Ke, Liyiming and LeBlanc, Devin and Levine, Sergey
               and Li-Bell, Adrian and Mothukuri, Mohith and Nair, Suraj and Pertsch, Karl and Ren, Allen Z.
               and Shi, Lucy Xiaoyang and Smith, Laura and Springenberg, Jost Tobias and Stachowicz, Kyle
               and Tanner, James and Vuong, Quan and Walke, Homer and Walling, Anna and Wang, Haohuan
               and Yu, Lili and Zhilinsky, Ury},
  title     = {\href{https://proceedings.mlr.press/v305/black25a.html}{{$\pi_{0.5}$: a Vision-Language-Action Model with Open-World Generalization}}},
  booktitle = {CoRL},
  pages     = {17--40},
  year      = {2025}
}

@article{prts,
  author    = {Zhang, Yang and Zhao, Jiangyuan and Fan, Chenyou and Yan, Fangzheng and Li, Tian
               and Tang, Haitong and Fu, Sen and Wu, Xuan'er and Weng, Qizhen and Zhang, Weinan and Li, Xiu
               and Zhang, Chi and Bai, Chenjia and Li, Xuelong},
  title     = {\href{https://arxiv.org/abs/2604.27472}{{PRTS: A Primitive Reasoning and Tasking System via Contrastive Representations}}},
  journal   = {arXiv:2604.27472},
  year      = {2026}
}

@article{resvla,
  author    = {Zhong, Yiming and He, Yaoyu and Yang, Zemin and Tian, Pengfei and Huang, Yifan
               and Huang, Qingqiu and Zhu, Xinge and Ma, Yuexin},
  title     = {\href{https://arxiv.org/abs/2604.21391}{{From Noise to Intent: Anchoring Generative VLA Policies with Residual Bridges}}},
  journal   = {arXiv:2604.21391},
  year      = {2026}
}

@inproceedings{robocasa,
  author    = {Nasiriany, Soroush and Maddukuri, Abhiram and Zhang, Lance and Parikh, Adeet and Lo, Aaron
               and Joshi, Abhishek and Mandlekar, Ajay and Zhu, Yuke},
  title     = {\href{https://arxiv.org/abs/2406.02523}{{RoboCasa}: Large-Scale Simulation of Everyday Tasks for Generalist Robots}},
  booktitle = {RSS},
  year      = {2024}
}

@inproceedings{rscl,
  author    = {Kim, Taeyoung and Lee, Jimin and Koo, Myungkyu and Kim, Dongyoung and Lee, Kyungmin
               and Kim, Changyeon and Seo, Younggyo and Shin, Jinwoo},
  title     = {\href{https://proceedings.mlr.press/v306/kim26ao.html}{Contrastive Representation Regularization for Vision-Language-Action Models}},
  booktitle = {ICML},
  pages     = {58254--58275},
  year      = {2026}
}

@article{starvla,
  author    = {{StarVLA Community}},
  title     = {\href{https://arxiv.org/abs/2604.05014}{{StarVLA: A Lego-like Codebase for Vision-Language-Action Model Developing}}},
  journal   = {arXiv:2604.05014},
  year      = {2026}
}

@inproceedings{vip,
  author    = {Ma, Yecheng Jason and Sodhani, Shagun and Jayaraman, Dinesh and Bastani, Osbert
               and Kumar, Vikash and Zhang, Amy},
  title     = {\href{https://arxiv.org/abs/2210.00030}{{VIP}: Towards Universal Visual Reward and Representation via Value-Implicit Pre-Training}},
  booktitle = {ICLR},
  year      = {2023}
}

@article{vjepa21,
  author    = {Mur-Labadia, Lorenzo and Muckley, Matthew and Bar, Amir and Assran, Mido and Sinha, Koustuv
               and Rabbat, Mike and LeCun, Yann and Ballas, Nicolas and Bardes, Adrien},
  title     = {\href{https://arxiv.org/abs/2603.14482}{{V-JEPA 2.1: Unlocking Dense Features in Video Self-Supervised Learning}}},
  journal   = {arXiv:2603.14482},
  year      = {2026}
}

@article{vjepa_policy,
  author    = {Zhang, Yang and Zhao, Jiangyuan and Fan, Chenyou and Hu, Jiayu and Yuan, Xiu and Bai, Chenjia
               and Li, Xiu},
  title     = {\href{https://arxiv.org/abs/2609.37250}{{V-JEPA Policy}: Building Effective World-Action Models on Predictive Visual Latents}},
  journal   = {arXiv:2609.37250},
  year      = {2026}
}

@article{vla_jepa,
  author    = {Sun, Jingwen and Zhang, Wenyao and Qi, Zekun and Ren, Shaojie and Liu, Zezhi and Zhu, Hanxin
               and Sun, Guangzhong and Jin, Xin and Chen, Zhibo},
  title     = {\href{https://arxiv.org/abs/2602.10098}{{VLA-JEPA: Enhancing Vision-Language-Action Model with Latent World Model}}},
  journal   = {arXiv:2602.10098},
  year      = {2026}
}

\end{document}